%% file: main.tex
\ifdefined\XeTeXversion\else\pdfoutput=1\fi
\documentclass[10pt]{article}
\usepackage[a4paper,margin=2.4cm]{geometry}
\usepackage[T1]{fontenc}
\usepackage[utf8]{inputenc}
\usepackage{lmodern}
\usepackage{amsmath,amssymb}
\usepackage{booktabs}
\usepackage{graphicx}
\usepackage{xcolor}
\usepackage[numbers,sort&compress]{natbib}
\usepackage{url}
\usepackage[hidelinks]{hyperref}
\usepackage{caption}
\input{generated/numbers.tex}
\newcommand{\cosd}{1-\cos}

\title{D\'ej\`a Vu in the Loss Curve?\\[3pt]
\large Model-generated material in evaluation data and the fall of pretraining loss}
\author{Martin Hofmann\\ Technische Universit\"at Ilmenau}
\date{December 2026}

\begin{document}
\maketitle

\begin{abstract}
In late 2026, OpenAI and Anthropic published the pretraining loss of their models over time. Each lab measures the loss on its own codebase. Both curves fall steeply in 2026. In the same years, language models wrote a growing share of new code, and such code can be part of the test data. Our thesis: a model scores well on material that it, or a model like it, has produced. This \emph{d\'ej\`a vu} lowers the loss. We test the thesis in a controlled experiment. A student network learns the features of an ImageNet teacher. Then we add the student's own predictions to the test set, round by round. The loss on this extended test set drops sharply. The loss on the original test set stays flat. To compare with the labs, we place our curve on their time axis and release, as a lab does, the best state of the student so far. With equal time for every round, our releases deviate from the published values by $\OABestMean\,\%$ and $\ANBestMean\,\%$ on average. With fitted start dates for the rounds, the deviation is $\OATimedMean\,\%$ and $\ANTimedMean\,\%$, and our releases show the same steep fall in 2026. The published curves could be an indication of this effect.
\end{abstract}

\section{Introduction}

\begin{figure}[t]
\centering
\includegraphics[width=\linewidth]{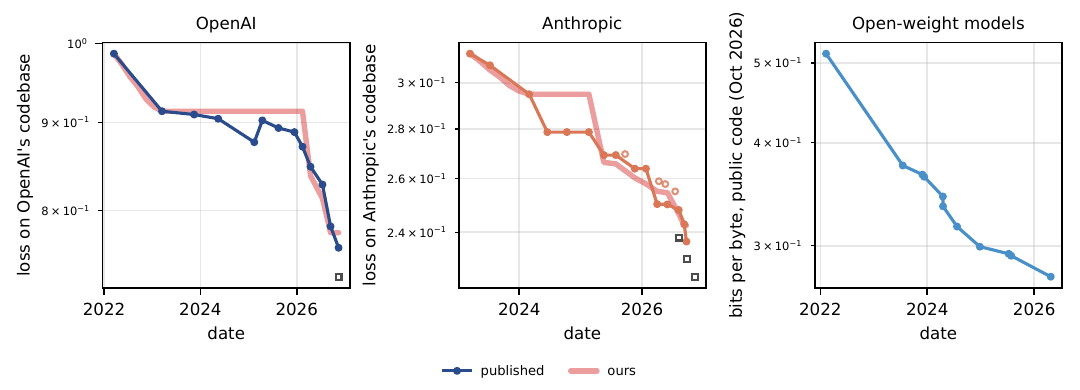}
\caption{Three published curves, and ours behind two of them. OpenAI and Anthropic: loss on the lab's own codebase, values as published in \citep{kaplan2026pacing}; the OpenAI values first appeared in \citep{pachocki2026perplexity}. Open-weight models: loss on public code, from \citep{owpl2026}. Lines join the released models (OpenAI) or the models with the lowest loss so far (Anthropic, open-weight). Hollow circles: released Anthropic models above the line. Hollow squares: unreleased models. Every panel has its own data and its own unit. Red, behind the two lab curves: the curve of our experiment, on the lab's time axis and scale.}
\label{fig:labs}
\end{figure}

On 22 November 2026, OpenAI published the pretraining loss of its models since GPT-3.5 \citep{pachocki2026perplexity}: the log-perplexity on a ``held-out dataset'' that is ``sourced from our internal codebase''. The curve falls slowly from 2023 to 2025 and steeply in 2026. OpenAI notes ``a steep acceleration in 2026''. On 4 December 2026, Anthropic published the same kind of curve for its own models, measured ``on Anthropic's codebase'' \citep{kaplan2026pacing}. It falls in steps, steeply again in 2026. A public repository adds a third curve: open-weight models, scored on public code files from October 2026 \citep{owpl2026}. Its authors write that ``code in new repositories is often written with AI assistance, which may favour newer models''. Figure~\ref{fig:labs} shows the three curves.

A falling loss is read as a better model. This reading assumes that the test data stay what they were. That is no longer certain. Language models write a growing share of new text \citep{liang2024mapping,liang2024monitoring} and code \citep{owpl2026}. This material enters the training data of later models, and earlier work studied what it does to the trained model, the ``curse of recursion'' \citep{shumailov2023curse,shumailov2024collapse,alemohammad2023mad,gerstgrasser2024inevitable}. The same material also enters test data. We study what it does there, to the measurement.

The idea is simple. A model that is scored on material that it, or a model like it, has produced has seen the answer before. Its loss on this material is low. We call this the d\'ej\`a vu effect. Our thesis has two parts. First: when a model's own predictions are added to the test set, the loss on this test set falls, and the loss on the test set without them does not. Second: as more predictions are added, this loss falls in the same way as the published curves fall over time.

We cannot test the thesis on the data of the labs, because these data are not public. So we build a small experiment in which we know for every test item whether it is real or produced by the model. The red line in Figure~\ref{fig:labs} is its result.

\section{Experiment}\label{sec:setup}

The experiment needs three things: a real world, a model that learns from it, and material that this model produces. We use ImageNet-1k \citep{russakovsky2015imagenet} without its labels. A frozen teacher, EVA-02 Large from timm \citep{fang2024eva02,wightman2019timm}, computes a feature vector for every image. This vector is the target. An image and its target form a \emph{real pair}. The student is an EfficientNet-B0 \citep{tan2019efficientnet}, trained from scratch. It learns to predict the target of an image. So the teacher stands for the real world, and the student's predictions stand for model-generated material.

We measure how far a prediction is from its target. The loss is the cosine distance $\cosd$ between the two. The labs report a log-perplexity, so for the comparison with their curves we also compute a cross-entropy: a softmax turns target and prediction into distributions over the feature dimensions. All numbers are means over three seeds.

The experiment has two parts. Phase 1 is the time before model-generated material exists. We train seven students from scratch, on 5, 10, 20, 30, 50, 75 and 100\,\% of the real training pairs. We test them on the 50{,}000 real validation pairs. This is the \emph{original test set}.

\begin{figure}[t]
\centering
\includegraphics[width=\linewidth]{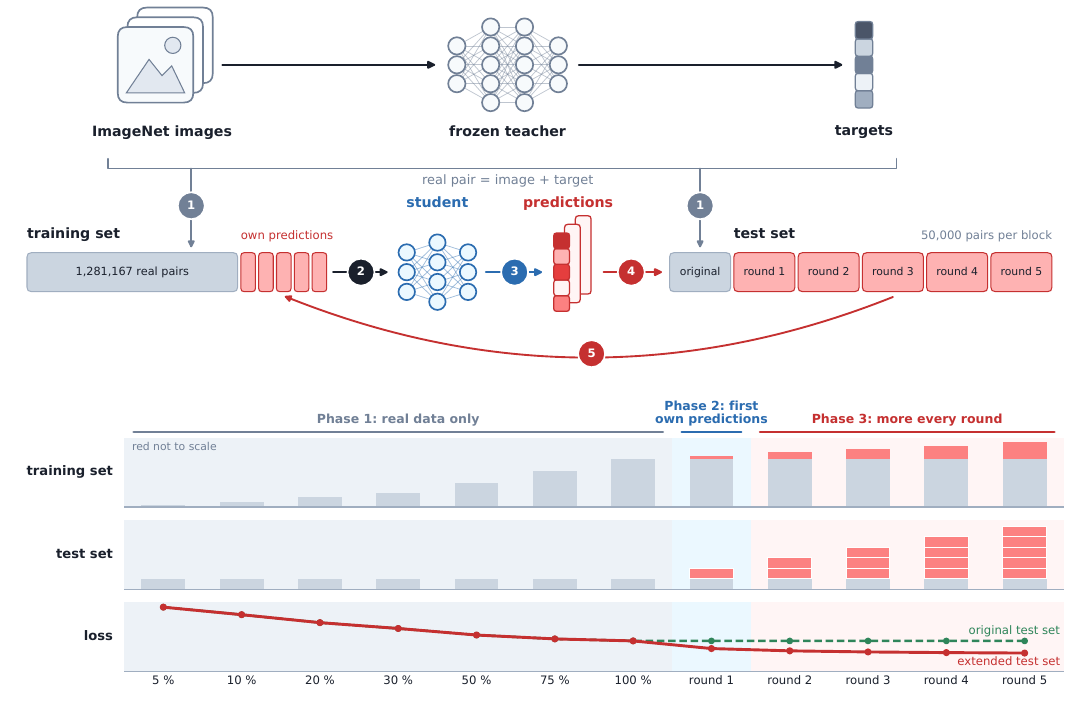}
\caption{\textbf{From real data to d\'ej\`a vu.} Top: a frozen teacher turns every ImageNet image into a target. The real pairs fill the training set and the original test set (1). Middle: the student learns from the training set (2). It predicts all test images (3). All predictions join the test set as a new block (4). A quarter of them joins the training set (5). The student trains again (2). Bottom: the same story over time, with the measured values. Phase 1: seven students learn from 5 to 100\,\% of the real pairs. Phase 2: the first block of own predictions arrives. Phase 3: one more block follows in every round.}
\label{fig:flow}
\end{figure}

After phase 1, model-generated material appears. We model this in five rounds (Fig.~\ref{fig:flow}). They start from the student trained on 100\,\%. In each round the student predicts all 50{,}000 test images. We freeze these predictions and add them to the test set as a new block of pairs. We also add a random quarter of the block to the training set. Then the student trains for ten epochs. The test set with the added blocks is the \emph{extended test set}. After round $r$, own predictions make up $r/(r+1)$ of it. In every round we report two losses: on the extended test set and on the original test set. A control trains for the same fifty epochs on the real pairs only.

\section{Results}\label{sec:results}

Phase 1 behaves like normal training: more real data give a lower loss. From 5\,\% to 100\,\% of the real pairs, the loss on the original test set falls from \TestCosdMeanFive{} to \TestCosdMeanHundred{} (Fig.~\ref{fig:flow}, bottom).

Then the rounds begin, and the two losses separate (Table~\ref{tab:sref}). The loss on the extended test set falls in five rounds from \SrefExtCosZero{} to \SrefExtCosFive; in cross-entropy, from \SrefCEZero{} to \SrefCEFive. The loss on the original test set does not fall: it is \SrefOrigCosZero{} before and \SrefOrigCosFive{} after. The control reaches \CtrlOrigCosFive. So the student has not become better on real data. Only the test set has changed.

\begin{table}[t]
\centering\small
\caption{Loss ($\cosd$) at the end of each round. Round 0 is the student trained on 100\,\% of the real pairs. Mean $\pm$ sd over 3 seeds. Bold: lowest value in the column.}
\label{tab:sref}
\input{generated/tab_sref.tex}
\end{table}

The reason for the fall is d\'ej\`a vu. The student agrees with its own earlier predictions: its loss on them is about \OwnCosFive, against 0.35 on real pairs. The loss on the extended test set is the mean over both kinds of pairs. So it falls as the share of own predictions grows. The fall does not even need training. Before the first training step of round 1, the student's loss on its fresh predictions is zero, and the loss on the extended test set is \StartROneCos, half of \SrefExtCosZero. The first part of the thesis holds.

\section{The published curves}\label{sec:labs}

The second part of the thesis compares this fall with the published curves. For the comparison, our curve needs the time axis and the scale of a lab. We set the time axis as follows. Phase 1 covers the time up to GPT-4 for OpenAI and up to Claude 3 Opus for Anthropic. Rounds 1 to \RMid{} cover the time from there to the end of 2026. Rounds 4 and 5 lie after the last published value, and we draw them at 2027. For the scale, we map our cross-entropy onto the loss of each lab through three fixed points: the first model, the end of phase 1 and the end of 2026. At these points the curves agree by construction. What happens between them is the comparison.

A published curve does not show every training state. It shows releases. So we also need a rule for releases. A lab releases its best model, and we do the same: at each release date of the lab we release the state of our student with the lowest loss so far. This matters because our curve is not smooth. Each round restarts the optimiser, so the loss first rises and then falls below the lowest value of the round before. The releases skip these rises.

One thing is still open: when the rounds start. We do not know when model-generated material entered the test data of the labs. So we look at two cases. In the first, every round gets the same time. In the second, we choose the three start dates that bring our releases closest to the published values.

\begin{figure}[t]
\centering
\includegraphics[width=\linewidth]{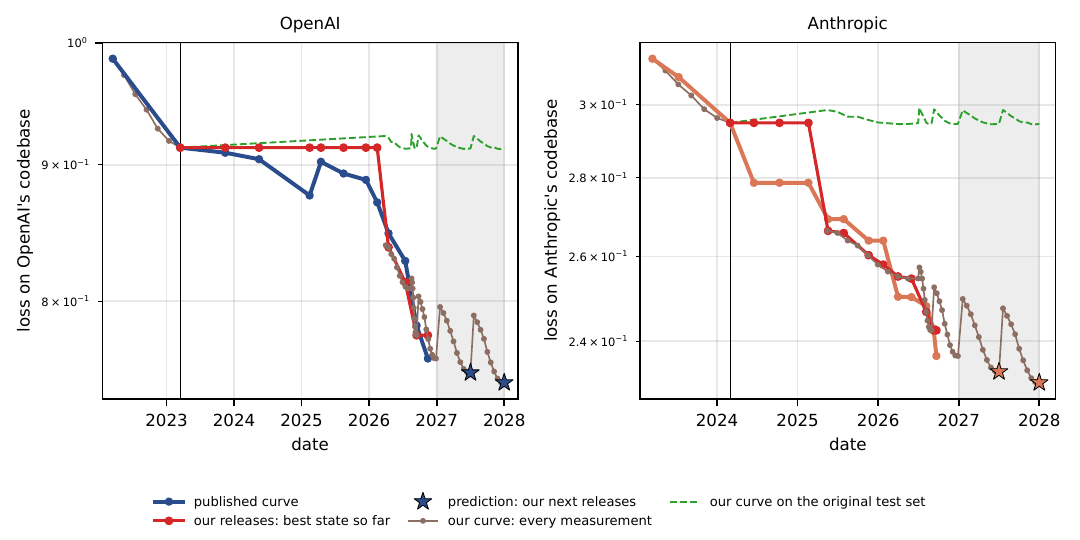}
\caption{\textbf{Our releases on the published curves.} Thick line: the published curve. Red: our releases, the best state so far at each release date of the lab. Thin brown line: our curve, every measurement, on the scale of the published curve, with fitted start dates for the rounds. Dashed: our curve on the original test set. Vertical line: end of phase 1. Grey band: rounds 4 and 5, drawn at 2027. Stars: our prediction, the best state after round 4 and after round 5. Their dates are open.}
\label{fig:fit}
\end{figure}

With equal time, our fall comes earlier than the published one. Our releases deviate from the published values by \OABestMean\,\% for OpenAI and \ANBestMean\,\% for Anthropic, on average over \OAFitN{} and \ANFitN{} release dates. With fitted start dates the deviation is \OATimedMean\,\% and \ANTimedMean\,\% (Fig.~\ref{fig:fit}). Our releases then stay flat after phase 1 and fall steeply in 2026, as the published curves do. They miss the early steps of the published curves; the largest deviation is \OATimedMax\,\% and \ANTimedMax\,\%. The fit puts the start of round 1 in \OARoundOneStart{} for OpenAI and in \ANRoundOneStart{} for Anthropic. So the d\'ej\`a vu effect supplies the size and the shape of the fall, and the start dates of the rounds set its timing. With this limit, the second part of the thesis holds.

Rounds 4 and 5 go beyond the published values, so they give a prediction. If more model-generated material enters the test data, the published loss falls further (stars in Fig.~\ref{fig:fit}). The experiment does not say when. The time axis of our rounds is free.

\section{Discussion and outlook}

The experiment shows that the effect can produce such a curve. Whether it does so at the labs depends on one condition: their test data must contain material that the model has produced or seen before. For a lab's codebase this is possible, because it can contain code written with the lab's own models. The published information does not settle the question. OpenAI reports its numbers ``for a fixed snapshot'' and gives no date for it \citep{pachocki2026perplexity}. Anthropic gives no details of its test data \citep{kaplan2026pacing}.

A fixed snapshot from before language models came into wide use looks like a safe choice. It does not rule the effect out, because test data also reach a model through other models. A model that was trained on the test data reproduces parts of them. This output is published, and later models train on it. Models share most of their training data, and some are trained on the output of others \citep{hinton2015distilling}. Such contamination of test data is documented for language-model benchmarks \citep{sainz2023trouble,oren2023proving,golchin2023timetravel}. So only two things rule the effect out. Either the test data are unpublished and unique, so that no model has seen them or anything derived from them. Or the training data are filtered for material that is too similar to the test data. The second is hard.

Our experiment has one student, so it does not cover this route through other models. The next step is an experiment with several students that train on each other's predictions.

\section{Conclusion}

Own predictions in the test set lower the loss on this test set in proportion to their share. The loss on the original test set stays where it was. When we release the best state so far and fit the start dates of the rounds, the resulting curve follows the published curves, including the steep fall in 2026. The published curves could therefore be an indication of a d\'ej\`a vu effect. Our experiment uses image features, one teacher and one student. It shows the mechanism and its size in this setting. The time axis in the comparison is our assignment.

\section*{Code and data}
Code, per-epoch logs, the published curve values used here and a script that regenerates every number and figure are at \url{https://github.com/CeadeS/deja-vu}.


\input{main.bbl}
\end{document}

%% file: generated/numbers.tex
\newcommand{\ANBestMean}{4.9}

\newcommand{\ANFitN}{12}

\newcommand{\ANRoundOneStart}{April 2025}

\newcommand{\ANTimedMax}{5.8}
\newcommand{\ANTimedMean}{2.5}

\newcommand{\CtrlOrigCosFive}{0.343}

\newcommand{\OABestMean}{8.7}

\newcommand{\OAFitN}{11}

\newcommand{\OARoundOneStart}{March 2026}

\newcommand{\OATimedMax}{4.8}
\newcommand{\OATimedMean}{2.1}

\newcommand{\OwnCosFive}{0.05}

\newcommand{\RMid}{3}

\newcommand{\SrefCEFive}{4.99}

\newcommand{\SrefCEZero}{6.44}

\newcommand{\SrefExtCosFive}{0.102}

\newcommand{\SrefExtCosZero}{0.346}

\newcommand{\SrefOrigCosFive}{0.348}
\newcommand{\SrefOrigCosZero}{0.346}

\newcommand{\StartROneCos}{0.173}

\newcommand{\TestCosdMeanFive}{0.911}
\newcommand{\TestCosdMeanHundred}{0.346}

\newif\ifsrefready\srefreadytrue

%% file: generated/tab_sref.tex
\begin{tabular}{r cccc}
\toprule
 & \multicolumn{3}{c}{with own predictions} & control \\
\cmidrule(lr){2-4}\cmidrule(lr){5-5}
round & extended test set & original test set & own predictions only & original test set \\
\midrule
0 & $0.3463 \pm 0.0013$ & $\mathbf{0.3463} \pm 0.0013$ & -- & $0.3463 \pm 0.0013$ \\
1 & $0.1939 \pm 0.0006$ & $0.3464 \pm 0.0011$ & $\mathbf{0.0414} \pm 0.0001$ & $0.3450 \pm 0.0013$ \\
2 & $0.1476 \pm 0.0004$ & $0.3468 \pm 0.0013$ & $0.0480 \pm 0.0003$ & $0.3444 \pm 0.0008$ \\
3 & $0.1251 \pm 0.0003$ & $0.3473 \pm 0.0008$ & $0.0511 \pm 0.0001$ & $0.3436 \pm 0.0008$ \\
4 & $0.1113 \pm 0.0005$ & $0.3475 \pm 0.0012$ & $0.0523 \pm 0.0003$ & $0.3430 \pm 0.0009$ \\
5 & $\mathbf{0.1018} \pm 0.0003$ & $0.3477 \pm 0.0010$ & $0.0526 \pm 0.0002$ & $\mathbf{0.3428} \pm 0.0015$ \\
\bottomrule
\end{tabular}